\pdfoutput=1
\PassOptionsToClass{12pt}{jmlr}
\documentclass[12pt]{colt2026}
\usepackage{times}
\usepackage[T1]{fontenc}
\usepackage{mathtools,booktabs,microtype,placeins}
\usepackage{algorithmic}
\usepackage{xurl}
\hypersetup{colorlinks=true,linkcolor=blue,citecolor=blue,urlcolor=blue,
 pdftitle={Online Newton Step without Mahalanobis Projections},pdfauthor={Haomin Bai, Yihan Zhang, and Lijun Zhang}}

\jmlrvolume{}\jmlryear{}
\jmlrproceedings{}{Preprint}
\jmlrworkshop{}
\editor{}
\makeatletter
\renewcommand*{\@titlefoot}{}
\makeatother

\newtheorem{lemma}{Lemma}

\newtheorem{remark}{Remark}
\newcommand{\R}{\mathbb{R}}
\newcommand{\B}{\mathbb{B}}
\newcommand{\Reg}{\operatorname{Reg}}
\newcommand{\E}{\mathbb{E}}
\newcommand{\tr}{\operatorname{tr}}
\newcommand{\norm}[1]{\left\lVert#1\right\rVert}
\title[Online Newton Step without Mahalanobis Projections]{Online Newton Step without Mahalanobis Projections}
\coltauthor{
  \Name{Haomin Bai} \Email{baihm@lamda.nju.edu.cn}\\
  \addr State Key Laboratory of Novel Software Technology, Nanjing, China\\
  School of Artificial Intelligence, Nanjing University, Nanjing, China \\
  \Name{Yihan Zhang} \Email{231830124@smail.nju.edu.cn}\\
  \addr School of Mathematics, Nanjing University, Nanjing, China \\
  \Name{Lijun Zhang} \Email{zhanglj@lamda.nju.edu.cn}\\
  \addr State Key Laboratory of Novel Software Technology, Nanjing, China\\
  School of Artificial Intelligence, Nanjing University, Nanjing, China}
\begin{document}
\raggedbottom
\maketitle
\begin{abstract}
Online Newton Step (ONS) achieves $O(d\log T)$ regret for exponentially concave losses in $d$ dimensions over $T$ rounds, but its Mahalanobis projection can be computationally expensive even on a Euclidean ball. In this paper, we propose Normalized ONS, a simple and efficient variant of ONS that completely eliminates Mahalanobis projections while retaining the regret guarantee. In each round, our algorithm updates an unconstrained iterate via a Newton step and uses its Euclidean projection for prediction. 
The main challenge is that the linearized regret at an unconstrained iterate can grow arbitrarily large and thereby invalidate the quadratic bound underlying ONS. Our key observation is that, after a standard gradient correction, moving from the prediction to the unconstrained iterate adds the same nonnegative amount to the linearized regret for every comparator. 
By rescaling the corrected gradient according to this common increase, we keep the linearized regret bounded and preserve the quadratic bound, thereby retaining the $O(d\log T)$ regret bound.
Overall, Normalized ONS requires only one Euclidean projection and $O(d^2)$ additional time per round on any compact convex set. We further illustrate its applications to online regression, stochastic optimization, and logistic bandits.
\end{abstract}
\begin{keywords}
Online convex optimization, exp-concave functions, online Newton step
\end{keywords}
\section{Introduction}
\label{sec:intro}
Online convex optimization (OCO) provides a general framework for sequential decision making~\citep{shalevshwartz2011,hazan2016}. In each round $t$, the learner chooses $x_t$ from a compact convex set $K\subseteq\R^d$, incurs a loss $f_t(x_t)$, and observes the gradient $\nabla f_t(x_t)$ of the convex loss function $f_t(\cdot)$. The goal of the learner is to minimize the regret, defined as the difference between its cumulative loss and that of the best fixed decision in hindsight, i.e.,
\begin{equation}
 \Reg_T=\sum_{t=1}^T f_t(x_t)-\min_{u\in K}\sum_{t=1}^T f_t(u).
 \label{eq:regret}
\end{equation}
For general convex functions with bounded gradients, online gradient descent (OGD) achieves an $O(\sqrt T)$ regret bound by performing a gradient update followed by a Euclidean projection in each round~\citep{zinkevich2003}. For exponentially concave (exp-concave) functions, \citet{hazan2007} exploit second-order information to improve this bound to $O(d\log T)$ with Online Newton Step (ONS). However, this improvement comes at a considerable computational cost. In particular, ONS replaces the Euclidean projection in OGD with a Mahalanobis projection under a time-varying metric. While the Newton update can be implemented in $O(d^2)$ time via the Sherman--Morrison formula~\citep{golub2013}, computing the Mahalanobis projection can be substantially more expensive. Even on a Euclidean ball, a standard implementation of the Mahalanobis projection involves a singular value decomposition that takes $O(d^3)$ time~\citep{mhammedi2019}.

To address this computational bottleneck, recent studies have explored two different approaches. The first approach, adopted by OQNS~\citep{oqns} and Barrier-ONS~\citep{barrierons}, eliminates Mahalanobis projections by incorporating a logarithmic barrier into the optimization objective. Although these algorithms efficiently approximate the inverse Hessian in most rounds, they occasionally need to recompute the full inverse. The second approach, taken by LightONS~\citep{lightons}, reduces the frequency of Mahalanobis projections by allowing the iterate to move within an enlarged ball. Whenever the iterate leaves the ball, however, LightONS still needs to approximate a Mahalanobis projection via bisection. Although these methods reduce the total running time, none of them guarantees $O(d^2)$ time in every round, even on a Euclidean ball. These limitations motivate the following question:
\begin{center}
\itshape
Can we eliminate Mahalanobis projections from ONS\\
while retaining its simplicity and logarithmic regret guarantee?
\end{center}

In this paper, we answer the above question in the affirmative by developing a simple and efficient algorithm, named \textbf{Normalized ONS}. Our work is inspired by the black-box reduction of \citet{cutkosky2018}, which allows one to convert an unconstrained online learning algorithm into a constrained one by separating prediction from optimization. Following this idea, we maintain an unconstrained iterate $z\in\R^d$ for Newton updates and use its Euclidean projection $x=\Pi_K(z)$ for prediction. The main challenge lies in exploiting the exponential concavity of the loss functions to achieve logarithmic regret.

To understand the difficulty, consider this reduction for general convex functions. By convexity and the gradient correction of \citet{cutkosky2020}, we have $f(x)-f(u)\le g^\top(x-u)\le w^\top(z-u)$ for every $u\in K$, where $g=\nabla f(x)$ and $w$ is the corrected gradient. 
Thus, we can bound the regret of the constrained learner by the linearized regret of the unconstrained learner.
For exp-concave losses, however, replacing $g^\top(x-u)$ with $w^\top(z-u)$ can invalidate the quadratic bound used by ONS~\citep{hazan2007} because the quadratic function is not monotone.
To address this difficulty, recall that the loss difference is first upper-bounded by an increasing logarithmic function of $g^\top(x-u)$. We can therefore replace $g^\top(x-u)$ with a larger value \emph{before} applying the quadratic approximation, as long as the new value does not exceed the upper bound used by ONS. 
Although $w^\top(z-u)$ satisfies the required lower bound, it can be arbitrarily large when $z$ is unconstrained.

Our key observation is that $w^\top(z-u)$ decomposes into a bounded term $w^\top(x-u)$ and a potentially unbounded term $w^\top(z-x)$. Since the latter is nonnegative and independent of $u$, we can rescale $w$ according to this term to recover the upper bound used by ONS while keeping the resulting inner product at least $g^\top(x-u)$. We can thus apply the same quadratic approximation, enabling unconstrained Newton updates while retaining the $O(d\log T)$ regret bound. Since gradient correction and normalization take $O(d)$ time, Normalized ONS requires only one Euclidean projection and $O(d^2)$ additional time per round.

As summarized in Table~\ref{tab:comparison}, Normalized ONS enjoys three advantages over existing methods. First, it retains the simple update rule of ONS without the full matrix inversions required by OQNS~\citep{oqns} and Barrier-ONS~\citep{barrierons}. Second, it avoids the occasional Mahalanobis projections used by LightONS~\citep{lightons}. Third, it works directly on any compact convex set without reducing the problem to optimization over an enclosing Euclidean ball. We further illustrate its applications to online regression, stochastic exp-concave optimization, and logistic bandits.

\begin{table}[t]
\raggedright
\small
\caption{Comparison of Normalized ONS with existing methods achieving logarithmic regret. Time bounds omit constant factors. $E_K$ and $M_K$ denote the costs of a Euclidean projection and a Mahalanobis projection onto $K$, respectively, and $\omega$ is the matrix multiplication exponent. We use the Euclidean projection reduction for ball-based methods and the first \textsc{FastProj} implementation for LightONS.}
\label{tab:comparison}
\setlength{\tabcolsep}{2.5pt}
\begin{tabular*}{\linewidth}{@{\extracolsep{\fill}}lcll@{}}
\toprule
Algorithm & Ball reduction & Mahalanobis projection & Worst-case time per round\\
\midrule
ONS & No & Every round & $M_K+d^2$\\
OQNS & Yes & None & $E_K+d^2\log(dT)+d^\omega$\\
Barrier-ONS & Yes & None & $E_K+d^2\log(dT)+d^\omega$\\
LightONS & Yes & On leaving the larger ball & $E_K+d^\omega\log T$\\
\textbf{Normalized ONS} & No & None & $\boldsymbol{E_K+d^2}$\\
\bottomrule
\end{tabular*}
\end{table}

\section{Related Work} \label{sec:related}
ONS is a standard method for online learning with exp-concave losses, achieving $O(d\log T)$ regret~\citep{hazan2007} and a small-loss regret bound under additional smoothness assumptions~\citep{orabona2012}. While updating the inverse matrix and taking a Newton step take $O(d^2)$ time per round, the Mahalanobis projection can be substantially more expensive, taking $O(d^3)$ time via a singular value decomposition even on a Euclidean ball~\citep{oqns}. For online linear prediction, \citet{luo2016} show that the Mahalanobis projection admits a closed-form solution when only the current scalar prediction is constrained, and \citet{calandriello2017} exploit the same structure for a kernelized update. However, this closed-form solution relies on this special constraint structure and does not extend to general convex sets.

For general convex sets, recent methods~\citep{oqns,barrierons,lightons} build on constraint-set reductions~\citep{cutkosky2018,cutkosky2020,pmlr-v178-mhammedi22a} to reduce the problem to online optimization over an enclosing Euclidean ball, and then handle the Mahalanobis projection on the ball in two ways. First, Online Quasi-Newton Step (OQNS)~\citep{oqns} and Barrier-ONS~\citep{barrierons} avoid Mahalanobis projections by maintaining feasibility with a logarithmic barrier. Both methods approximate the inverse Hessian via Taylor expansions and occasionally recompute a full matrix inverse. Second, LightONS~\citep{lightons} defers the Mahalanobis projection until the iterate exits a larger concentric ball, where it approximates the projection via bisection. Although these methods reduce the total running time, they still rely on a ball reduction and incur a worst-case per-round cost exceeding the $O(d^2)$ cost of a Newton update, even on a Euclidean ball.

\section{Normalized Online Newton Step}
\label{sec:algorithm}
Let $K\subseteq\R^d$ be a compact convex set of diameter at most $D>0$. We assume that each $f_t$ is differentiable on $K$ and satisfies
\begin{equation}
 \norm{\nabla f_t(x)}\le G\quad\text{for all }x\in K,
 \qquad \exp(-\alpha f_t(\cdot))\ \text{is concave on }K
 \label{eq:assumptions}
\end{equation}
for $\alpha,G>0$. We write $\norm\cdot$ for the Euclidean norm, $\B=\{x\in\R^d:\norm x\le1\}$ for the unit ball, and $\Pi_K$ for the Euclidean projection onto $K$. For $u\in K$, $x\in\R^d$, and $A\succ0$, we define $\Reg_T(u)=\sum_{t=1}^T(f_t(x_t)-f_t(u))$ and $\norm{x}_A^2=x^\top Ax$.

\subsection{From a bounded iterate to a bounded inner product}
\label{sec:reduction}
In ONS \citep{hazan2007}, the Mahalanobis projection determines both the next prediction and the starting point of the next update. In our parameterization, ONS initializes $x_1\in K$ and $A_0=\lambda I$ with regularization $\lambda>0$. After observing $g_t=\nabla f_t(x_t)$, it performs the updates
\[
  A_t=A_{t-1}+\beta g_tg_t^\top,
  \qquad
  x_{t+1}=\Pi_K^{A_t}(x_t-A_t^{-1}g_t),
\]
where $\beta>0$, and $\Pi_K^A(y)=\operatorname*{arg\,min}_{x\in K}\norm{x-y}_A^2$ denotes the Mahalanobis projection.

To avoid computing $\Pi_K^{A}$, we follow the reduction of \citet{cutkosky2018} to separate prediction from optimization. Omitting the round index $t$ for clarity, we maintain an unconstrained iterate $z\in\R^d$ and predict its Euclidean projection $x=\Pi_K(z)$. The challenge is to use the gradient $g=\nabla f(x)$ observed at $x$ to perform an update from $z$. For convex losses, \citet{cutkosky2020} defines the corrected gradient
\begin{equation}
 w=g+[-g^\top v]_+v,\qquad
 v=\begin{cases}
   \dfrac{z-x}{\norm{z-x}}, & z\notin K,\\[4pt]
   0, & z\in K,
 \end{cases}
 \label{eq:lightfeedback}
\end{equation}
where $[a]_+=\max\{0,a\}$. This correction ensures $\norm w\le\norm g$ and $g^\top(x-u)\le w^\top(z-u)$ for every $u\in K$, which yields the linear bound $f(x)-f(u)\le w^\top(z-u)$ by convexity.

For exp-concave losses, however, ONS relies on a stronger quadratic bound~\citep{hazan2007}. The tangent inequality for the concave function $e^{-\alpha f}$ gives $0<e^{\alpha(f(x)-f(u))}\le 1+\alpha g^\top(x-u)$. Since $g^\top(x-u)\le\norm g\,\norm{x-u}\le GD$, taking logarithms and applying a quadratic upper bound on $(-1/\alpha,GD]$ yields, for a suitable $\beta>0$,
\begin{equation}
 f(x)-f(u)\le \frac{1}{\alpha}\log\big(1+\alpha g^\top(x-u)\big)
 \le g^\top(x-u)-\frac{\beta}{2}\big(g^\top(x-u)\big)^2 .
 \label{eq:usual}
\end{equation}
We highlight that the negative quadratic term in \eqref{eq:usual} is crucial for achieving logarithmic regret, as it exactly offsets the increase $\tfrac{\beta}{2}(g^\top(x-u))^2$ in the potential $\tfrac12\norm{x-u}_A^2$ when ONS updates $A$ to $A+\beta gg^\top$. For a Newton step from $z$ with a surrogate gradient $h$, the update from $A$ to $A+\beta hh^\top$ increases the potential $\tfrac12\norm{z-u}_A^2$ by $\tfrac{\beta}{2}(h^\top(z-u))^2$, which no longer matches \eqref{eq:usual}. To restore the cancellation, we seek a vector $h$ such that
\begin{equation}
 f(x)-f(u)\le h^\top(z-u)-\frac{\beta}{2}\big(h^\top(z-u)\big)^2
 \qquad\text{for all }u\in K .
 \label{eq:desired}
\end{equation}

A natural choice is to set $h=w$ in \eqref{eq:desired}, where $w$ is the corrected gradient in \eqref{eq:lightfeedback}. Although the gradient correction ensures that $g^\top(x-u)\le w^\top(z-u)$, replacing $g^\top(x-u)$ with $w^\top(z-u)$ in the quadratic bound in \eqref{eq:usual} may invalidate the inequality, since the quadratic function decreases beyond $1/\beta$ and $w^\top(z-u)$ can be arbitrarily large.
To address this difficulty, we propose to make the substitution \emph{before} applying the quadratic approximation. Specifically, since the logarithm in \eqref{eq:usual} is monotonically increasing, we can safely replace $g^\top(x-u)$ with any larger value in the logarithmic upper bound. As long as this value does not exceed $GD$, we can further apply the same quadratic approximation with the same $\beta$. Therefore, to establish \eqref{eq:desired}, it suffices to find a vector $h$ satisfying
\begin{equation}
 g^\top(x-u)\le h^\top(z-u)\le GD,\qquad \forall u\in K.
 \label{eq:target}
\end{equation}
The corrected gradient $w$ already satisfies the lower bound in \eqref{eq:target}. To enforce the upper bound, observe that $w^\top(x-u)\le\norm w\,\norm{x-u}\le GD$ since $x,u\in K$ and $\norm w\le G$. Let $s=w^\top(z-x)\ge0$, where the inequality follows by taking $u=x$ in the lower bound. We then have
\[
    w^\top(z-u)=w^\top(x-u)+s\le GD+s.
\]
This suggests that normalizing $w$ as $h=\frac{GD}{GD+s}w$ ensures $h^\top(z-u)\le GD$ for every $u\in K$. As the following lemma shows, this normalization also preserves the lower bound in \eqref{eq:target}.

\begin{lemma}\label{lem:normalization}
For any $z\in\R^d$ and $g\in\R^d$ with $\norm g\le G$, let $x=\Pi_K(z)$, take $w$ from \eqref{eq:lightfeedback}, and set
\begin{equation}
 h=\frac{w}{1+s/(GD)},\qquad s=w^\top(z-x).
 \label{eq:normalization}
\end{equation}
Then $\norm h\le\norm g$ and $g^\top(x-u)\le h^\top(z-u)\le GD$ for every $u\in K$.
\end{lemma}
By Lemma~\ref{lem:normalization}, the normalized gradient $h$ satisfies \eqref{eq:target} and hence gives the desired loss bound \eqref{eq:desired} for a suitable $\beta>0$, restoring the cancellation needed for a Newton step from $z$.

\subsection{Algorithm and computational complexity}
\label{sec:implementation}
Building on the normalization scheme in Section~\ref{sec:reduction}, we propose Normalized ONS in Algorithm~\ref{alg:ons}. In each round $t$, it predicts $x_t=\Pi_K(z_t)$ (line~3), computes the corrected gradient $w_t$ and its normalized version $h_t$ (line~4), and takes an unconstrained Newton step from $z_t$ (lines~5--6).
\begin{algorithm}[t]
\floatconts{alg:ons}
  {\caption{Normalized Online Newton Step (Normalized ONS)}}
  {\begin{algorithmic}[1]
    \STATE Initialize $z_1\in K$ and $A_0=\lambda I$ for $\lambda,\beta>0$
    \FOR{$t=1,2,\ldots$}
      \STATE Predict $x_t=\Pi_K(z_t)$ and observe $g_t=\nabla f_t(x_t)$
      \STATE Compute $w_t$ and $h_t$ from $(z_t,x_t,g_t)$ via \eqref{eq:lightfeedback} and \eqref{eq:normalization}, respectively
      \STATE $A_t\leftarrow A_{t-1}+\beta h_th_t^\top$
      \STATE $z_{t+1}\leftarrow z_t-A_t^{-1}h_t$
    \ENDFOR
  \end{algorithmic}
  }
\end{algorithm}

We note that lines~3 and~4 require one Euclidean projection onto $K$ and $O(d)$ additional time. To implement lines~5 and~6, we maintain $P_t=A_t^{-1}$ directly and use the Sherman--Morrison formula~\citep{golub2013} to obtain the equivalent updates
\begin{equation}\label{eq:step}
 P_t=P_{t-1}-\frac{\beta q_tq_t^\top}{1+\beta h_t^\top q_t} \quad
 \text{and} \quad z_{t+1}=z_t-\frac{q_t}{1+\beta h_t^\top q_t},
\end{equation}
where $P_0=\lambda^{-1}I$ and $q_t=P_{t-1}h_t$.
Computing $q_t$ and updating $P_t$ require one matrix-vector product and one rank-one update, respectively. Thus, each round takes $E_K+O(d^2)$ time, where $E_K$ denotes the time for one Euclidean projection onto $K$. When $K$ is a Euclidean ball, $E_K=O(d)$, giving $O(d^2)$ time per round.

\subsection{Regret analysis}
\label{sec:results}
We now establish a regret bound for Normalized ONS and characterize the valid range of $\beta$. We call a weight $\beta>0$ \emph{admissible} if $\frac{1}{\alpha}\log(1+\alpha b)\le b-\frac{\beta}{2}b^2$ holds for all $b\in(-1/\alpha,GD]$.
\begin{theorem}\label{thm:ons}
Suppose \eqref{eq:assumptions} holds. Let $\lambda>0$ and let $\beta$ be admissible. Then for every $u\in K$ and $T\ge1$, Algorithm~\ref{alg:ons} satisfies
\begin{align}
     \Reg_T(u)&\le
 \frac{\lambda}{2}\norm{z_1-u}^2
 +\frac{1}{2\beta}\log\det\left(I+
              \frac{\beta}{\lambda}\sum_{t=1}^T h_th_t^\top\right)
 -\frac12\norm{z_{T+1}-u}_{A_T}^2 \label{eq:det} \\
 &\le\frac{\lambda}{2}\norm{z_1-u}^2+
 \frac{d}{2\beta}\log\left(1+\frac{\beta G_T}{\lambda d}\right), \label{eq:energy}
\end{align}
where $G_T=\sum_{t=1}^T\norm{g_t}^2$.
\end{theorem}
For fixed $\lambda$ and $G_T>0$, the right-hand side of~\eqref{eq:energy} decreases with $\beta$. We therefore identify the largest admissible weight as follows.
\begin{lemma}\label{lem:admissible}
The admissible weights form the interval $(0,\beta_*]$, where
\begin{equation}
 \beta_*=\frac{2}{GD}\left(1-\frac{\log(1+\alpha GD)}{\alpha GD}\right).
 \label{eq:generalbeta}
\end{equation}
\end{lemma}

\begin{remark}\label{rem:ons}
\normalfont
Setting $\beta=\beta_*$ in \eqref{eq:energy} yields $\Reg_T\le\frac{d}{2\beta_*}\log T+O(1)$, since $G_T\le G^2T$ and $\norm{z_1-u}\le D$. Thus, Normalized ONS matches the $O(d\log T)$ regret bound of ONS on general compact convex sets while requiring only one Euclidean projection and $O(d^2)$ additional time per round.
\end{remark}
The proofs of Theorem~\ref{thm:ons} and Lemma~\ref{lem:admissible} are provided in Appendices~\ref{sec:onsproof} and~\ref{sec:betaproof}, respectively.

\section{Applications} \label{sec:applications}
Following \citet{lightons}, we illustrate three applications of Normalized ONS. Throughout this section, we set $\lambda=1$ and choose $\beta=\beta_*$ as in~\eqref{eq:generalbeta} for each application.

\paragraph{Online regression.}
In each round $t$, given a feature vector $a_t$, the learner predicts $a_t^\top x_t$ before observing the response $y_t$. On $K=\B$, we consider the squared loss $f_t(x)=(a_t^\top x-y_t)^2/4$ with $\norm{a_t}\le1$ and $|y_t|\le1$. For squared loss, \citet{orabona2012} show that the regret of ONS grows at most logarithmically with the cumulative loss $L_T(u)=\sum_{t=1}^T f_t(u)$ of a fixed $u\in\B$. Normalized ONS retains this small-loss guarantee because~\eqref{eq:energy} depends on the sum of squared gradient norms $G_T$. Indeed, $f_t$ satisfies~\eqref{eq:assumptions} with $\alpha=1/2$ and $G=1$, and $\norm{\nabla f_t(x)}^2=\norm{a_t}^2 f_t(x)\le f_t(x)$. Evaluating at $x_t$ and summing over $t$ gives $G_T\le\Reg_T(u)+L_T(u)$. Substituting this bound into~\eqref{eq:energy} and following the argument of~\citet[Theorem 1]{orabona2012}, we obtain $\Reg_T(u)=O(1+d\log(1+L_T(u)/d))$.

\paragraph{Stochastic exp-concave optimization.}
In stochastic optimization, the goal is to minimize the expected loss $F(x)=\E_{\xi\sim\mathcal{P}}[f(x;\xi)]$ over a compact convex set $K$. Exp-concave losses arise in several fundamental learning problems, including portfolio selection and support vector classification with the squared hinge loss~\citep{koren2015}. Using the online-to-batch conversion of \citet[Corollary~5.2]{shalevshwartz2011}, we can apply Normalized ONS and output the averaged iterate $\bar x_T=T^{-1}\sum_{t=1}^T x_t$, guaranteeing $\E[F(\bar x_T)-F(u)]\le\E[\Reg_T(u)]/T$ for any minimizer $u$ of $F$ on $K$. Combining this bound with Theorem~\ref{thm:ons} yields an expected excess risk of $O((d\log T)/T)$, and for $T\ge3$, \citet[Corollary~2]{mehta2017} further gives $F(\bar x_T)-F(u)=O((d\log T+\log(1/\delta))/T)$ with probability at least $1-\delta$.

\paragraph{Logistic bandits.}
In logistic bandits~\citep{filippi2010,faury2020}, the learner selects an arm $a_t$ from a finite set $\mathcal A_t\subseteq\B$ in each round $t$ and observes a binary reward $y_t\in\{0,1\}$ with conditional mean $(1+e^{-a_t^\top\theta_*})^{-1}$, where $\norm{\theta_*}\le R$. To estimate the unknown parameter $\theta_*$ from the observed rewards, we consider the negative log-likelihood of the Bernoulli model given by $f_t(\theta)=\log(1+e^{a_t^\top\theta})-y_t a_t^\top\theta$. Since this loss is $1$-Lipschitz and $e^{-R}$-exp-concave on $K=R\B$, we can use Normalized ONS to estimate $\theta_*$ online. Applying the regret bound in Theorem~\ref{thm:ons} within the GLOC framework yields $O(d\sqrt T\log T+\sqrt{dT\log T\log(1/\delta)})$ regret with probability at least $1-\delta$~\citep{jun2017}.

Across all three applications, Normalized ONS matches the rates of ONS while replacing the Mahalanobis projection with a single Euclidean projection and requiring only $O(d^2)$ additional time per update. On a Euclidean ball, this reduces the cost of each online update from $O(d^3)$ for ONS using a singular value decomposition to $O(d^2)$.

\section{Conclusion} \label{sec:conclusion}
In this paper, we propose Normalized ONS for online convex optimization with exp-concave losses. The algorithm eliminates Mahalanobis projections by performing unconstrained Newton updates and using Euclidean projections for prediction. By normalizing the corrected gradient, we preserve the quadratic bound underlying classical ONS. This allows Normalized ONS to achieve $O(d\log T)$ regret on general compact convex sets with only one Euclidean projection and $O(d^2)$ additional time per round. Finally, we illustrate its applications to online regression, stochastic exp-concave optimization, and logistic bandits.

\bibliography{ref}

\clearpage
\appendix
\section{Proofs}
\label{sec:analysis}
\subsection{Proof of Lemma~\ref{lem:normalization}}
\label{sec:normalizationproof}
If $z\in K$, then $x=z$, $s=0$, and $h=w=g$, so the claim follows from $\norm g\,\norm{x-u}\le GD$. For $z\notin K$, we proceed in three steps. First, we show that $s\ge0$ and $\norm w\le\norm g$, which gives the norm bound $\norm h\le\norm g$. Next, we establish the bound $g^\top(x-u)\le w^\top(x-u)\le GD$ at the projected point $x$. Finally, we rewrite $h^\top(z-u)$ as a convex combination of $w^\top(x-u)$ and $GD$ to transfer both bounds to $z$.

First, set $v=(z-x)/\norm{z-x}$, so that $\norm v=1$. To verify $s\ge0$ and $\norm w\le\norm g$, we use \eqref{eq:lightfeedback} and the identity $(g^\top v)[-g^\top v]_+=-[-g^\top v]_+^2$ to compute
\begin{align*}
 w^\top v &= g^\top v+[-g^\top v]_+=[g^\top v]_+\ge0,\\
 \norm w^2 &= \norm g^2+2[-g^\top v]_+(g^\top v)+[-g^\top v]_+^2
            = \norm g^2-[-g^\top v]_+^2\le\norm g^2.
\end{align*}
It follows that $s=w^\top(z-x)=\norm{z-x}[g^\top v]_+\ge0$ and hence $\norm h=\norm w/(1+s/(GD))\le\norm w\le\norm g$.

Next, we fix any $u\in K$ and establish the bound on $w^\top(x-u)$. For the lower bound, the optimality condition for the Euclidean projection gives $(z-x)^\top(u-x)\le0$, so $v^\top(x-u)\ge0$ and
\[
 w^\top(x-u)=g^\top(x-u)+[-g^\top v]_+\,v^\top(x-u)\ge g^\top(x-u).
\]
For the upper bound, Cauchy--Schwarz together with $\norm w\le\norm g\le G$ and $\norm{x-u}\le D$ gives $w^\top(x-u)\le\norm w\,\norm{x-u}\le GD$.

To transfer both bounds to $h^\top(z-u)$, we use \eqref{eq:normalization} to write
\begin{equation}
 h^\top(z-u)=\frac{w^\top(x-u)+s}{1+s/(GD)}
 =\frac{GD}{GD+s}\,w^\top(x-u)+\frac{s}{GD+s}\,GD .
 \label{eq:combination}
\end{equation}
Both $w^\top(x-u)$ and $GD$ lie in $[g^\top(x-u),GD]$, so their convex combination satisfies $g^\top(x-u)\le h^\top(z-u)\le GD$.

\subsection{Proof of Theorem~\ref{thm:ons}}
\label{sec:onsproof}
Fix $u\in K$ and set $\Delta_t=f_t(x_t)-f_t(u)$ and $b_t=h_t^\top(z_t-u)$. Applying Lemma~\ref{lem:normalization} to $(z_t,g_t)$ gives $g_t^\top(x_t-u)\le b_t\le GD$ and $\norm{h_t}\le\norm{g_t}$. By the tangent inequality for $e^{-\alpha f_t}$ at $x_t$ and the bound on $b_t$, we have
\begin{equation}
 e^{\alpha\Delta_t}\le1+\alpha g_t^\top(x_t-u)
 \le1+\alpha b_t,\qquad b_t\le GD.
 \label{eq:transfer}
\end{equation}
Hence $b_t\in(-1/\alpha,GD]$. Taking logarithms and using the admissibility of $\beta$ yields
\begin{equation}
 \Delta_t\le b_t-\frac{\beta}{2}b_t^2.
 \label{eq:comparison}
\end{equation}
We first expand the squared distance to $u$ before and after the Newton step, using the same matrix $A_t$ for both distances. Since $z_{t+1}=z_t-A_t^{-1}h_t$, we have
\begin{align*}
 \norm{z_{t+1}-u}_{A_t}^2
 &=\norm{z_t-u-A_t^{-1}h_t}_{A_t}^2\\
 &=\norm{z_t-u}_{A_t}^2-2(z_t-u)^\top A_t A_t^{-1}h_t+\norm{A_t^{-1}h_t}_{A_t}^2\\
 &=\norm{z_t-u}_{A_t}^2-2b_t+h_t^\top A_t^{-1}h_t .
\end{align*}
For the distances to telescope across rounds, we express the first term on the right in terms of $A_{t-1}$. The update $A_t=A_{t-1}+\beta h_th_t^\top$ gives
\begin{equation*}
 \norm{z_t-u}_{A_t}^2=\norm{z_t-u}_{A_{t-1}}^2+\beta\big(h_t^\top(z_t-u)\big)^2=\norm{z_t-u}_{A_{t-1}}^2+\beta b_t^2 .
\end{equation*}
Substituting this expression into the expansion above and rearranging yields
\begin{equation}
 2b_t-\beta b_t^2=\norm{z_t-u}_{A_{t-1}}^2-\norm{z_{t+1}-u}_{A_t}^2+h_t^\top A_t^{-1}h_t .
 \label{eq:potential}
\end{equation}
To bound the last term in \eqref{eq:potential}, recall that $P_t=A_t^{-1}$ and $q_t=P_{t-1}h_t$, and set $m_t=1+\beta h_t^\top q_t$. Multiplying the update for $P_t$ in \eqref{eq:step} on the right by $h_t$ gives
\[
 A_t^{-1}h_t
 =P_{t-1}h_t-\frac{\beta q_t(q_t^\top h_t)}{m_t}
 =q_t-\frac{m_t-1}{m_t}q_t
 =\frac{q_t}{m_t}.
\]
Since $A_t=A_{t-1}+\beta h_th_t^\top$, the matrix determinant lemma gives
\[
 \det A_t
 =\det A_{t-1}\big(1+\beta h_t^\top A_{t-1}^{-1}h_t\big)
 =m_t\det A_{t-1}.
\]
Thus, using $1-m_t^{-1}\le\log m_t$, we obtain
\[
 \beta h_t^\top A_t^{-1}h_t
 =\frac{\beta h_t^\top q_t}{m_t}
 =1-m_t^{-1}\le\log m_t=\log\frac{\det A_t}{\det A_{t-1}} .
\]
Combining \eqref{eq:comparison} and \eqref{eq:potential} with the above inequality gives
\[
 2\Delta_t\le
 \norm{z_t-u}_{A_{t-1}}^2-\norm{z_{t+1}-u}_{A_t}^2
 +\frac{1}{\beta}\log\frac{\det A_t}{\det A_{t-1}}.
\]
Summing over $t=1,\ldots,T$ and telescoping both the squared distances and the log-determinant terms yields
\[
 2\Reg_T(u)\le
 \norm{z_1-u}_{A_0}^2-\norm{z_{T+1}-u}_{A_T}^2
 +\frac{1}{\beta}\log\frac{\det A_T}{\det A_0}.
\]
Since $A_0=\lambda I$, the initial term is $\norm{z_1-u}_{A_0}^2=\lambda\norm{z_1-u}^2$ and $\det A_T/\det A_0=\det(A_T/\lambda)$. Dividing by two gives \eqref{eq:det}.

Finally, we derive \eqref{eq:energy} by bounding the log-determinant term in \eqref{eq:det}. Applying the arithmetic--geometric mean inequality to the eigenvalues of $A_T/\lambda$ gives
\[
 \det(A_T/\lambda)^{1/d}
 \le\frac{\tr(A_T)}{\lambda d}
 =1+\frac{\beta}{\lambda d}\sum_{t=1}^T\norm{h_t}^2
 \le 1+\frac{\beta G_T}{\lambda d},
\]
where the equality uses $\tr(h_th_t^\top)=\norm{h_t}^2$ and the last inequality follows from Lemma~\ref{lem:normalization}. Taking logarithms and multiplying by $d$ bounds $\log\det(A_T/\lambda)$ by $d\log(1+\beta G_T/(\lambda d))$. Substituting this bound into \eqref{eq:det} and dropping the nonpositive terminal term yields \eqref{eq:energy}.

\subsection{Proof of Lemma~\ref{lem:admissible}}
\label{sec:betaproof}
At $b=0$, the admissibility inequality holds with equality. For $b>-1/\alpha$ with $b\ne0$, we rearrange the inequality to obtain
\begin{equation}
 \beta\le\frac{2}{b^2}\left(b-\frac1\alpha\log(1+\alpha b)\right)
 =\frac{2}{b^2}\int_0^b\frac{\alpha r}{1+\alpha r}\,dr
 =2\alpha\int_0^1\frac{s}{1+\alpha bs}\,ds .
 \label{eq:integral}
\end{equation}
Since the last integral decreases with $b$, the tightest constraint on $(-1/\alpha,GD]$ occurs at $b=GD$. Evaluating \eqref{eq:integral} at this point gives
\[
 \beta\le\frac{2}{(GD)^2}\left(GD-\frac{1}{\alpha}\log(1+\alpha GD)\right)
 =\frac{2}{GD}\left(1-\frac{\log(1+\alpha GD)}{\alpha GD}\right)
 =\beta_* .
\]
Thus $\beta>0$ is admissible if and only if $\beta\le\beta_*$.

\end{document}